\documentclass[onecolumn,letterpaper]{article}
\IfFileExists{latexml.sty}{\RequirePackage{latexml}}{\newif\iflatexml}
\iflatexml
  \usepackage{authblk}
  \usepackage{amsmath,hyperref,placeins}
  \usepackage[round,authoryear]{natbib}
\else
  \usepackage{openhelix-layout}
\fi

\usepackage{booktabs}
\usepackage{float}
\usepackage{graphicx}
\usepackage{array}
\usepackage{tabularx}
\newcolumntype{Y}{>{\raggedright\arraybackslash}X}
\usepackage{xcolor} 

\title{\LARGE SLA-TriMix: A RoboSynChallenge Technical Report}
\author[1,*]{Yinuo Ge}
\author[1,*]{Yifan Liu}
\author[2,*]{Wei Shan}
\author[1,*,lead]{Zepeng Lin}
\author[2,*]{Muyang Li}
\author[3,*]{Qichao Zhao}
\iflatexml\else
\let\reportFirstAuthorRow\authorlist
\renewcommand{\authorlist}{}
\fi
\author[2,corresponding]{Cen Chen}
\author[1,corresponding]{Huiping Zhuang}
\iflatexml
\affil[1]{MIAA Lab, South China University of Technology, Guangzhou, China}
\affil[2]{HCC Lab, South China University of Technology, Guangzhou, China}
\affil[3]{Tsinghua University}
\affil[*]{Equal Contribution}
\affil[lead]{Project Lead}
\affil[corresponding]{Corresponding Authors}
\else
\let\reportSecondAuthorRow\authorlist
\renewcommand{\authorlist}{\reportFirstAuthorRow\par\noindent\reportSecondAuthorRow}
\affiliation[1]{MIAA Lab}
\affiliation[2]{HCC Lab}
\affiliation{South China University of Technology, Guangzhou, China}
\let\reportMainAffiliations\affiliationlist
\renewcommand{\affiliationlist}{\reportMainAffiliations\par\noindent\affiliationformat[3]{Tsinghua University}}
\contribution[*]{Equal Contribution}
\contribution[\dagger]{Project Lead}
\contribution[\ddagger]{Corresponding Authors}

\fi
\begin{document}
\maketitle

\begin{abstract}
Synthetic demonstrations offer a scalable complement to scarce
real-robot data, but limited spatial coverage and discrepancies
between simulated and real execution can constrain their effectiveness.
We present SLA-TriMix, a data generation and policy training pipeline
for bimanual manipulation in RoboSynChallenge.
Using 565 curated real-robot demonstrations as references, we align
simulator control, camera configurations, and expert behaviors with
real execution to cross the sim2real gap. We combine feasibility-constrained, coverage-balanced
sampling with domain randomization to generate 9{,}000 synthetic
trajectories across ten tasks, with 900 trajectories per task.
Building on SLA, a $\pi_{0.5}$-based policy with OmniVGGT spatial
feature distillation, we introduce TriMix, a three-stage training
schedule comprising synthetic multi-task training, real-data
multi-task adaptation, and task-specific real-data fine-tuning.
In the official RoboSynChallenge real-world finals, SLA-TriMix ranked third
worldwide with a success rate of 53\% (106 out of 200 trials).
\iflatexml
\par\includegraphics[alt={Blue circular seal of South China University of Technology.},height=30bp]{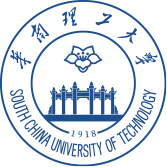}\quad
\includegraphics[alt={Purple circular seal of Tsinghua University.},height=30bp]{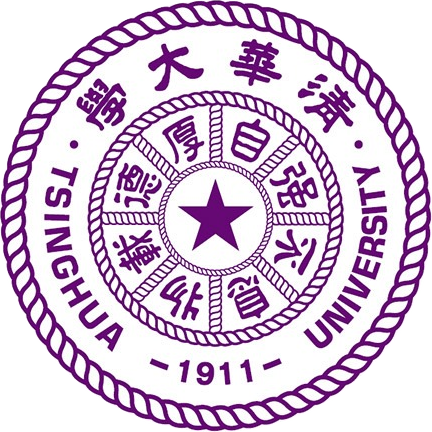}%
\else
\hfill\makebox[0pt][r]{%
  \raisebox{.5ex}[0pt][0pt]{%
    \raisebox{-.5\height}{\includegraphics[height=30bp]{scut_emblem_qichao.png}}\hspace{9bp}%
    \raisebox{-.5\height}{\includegraphics[height=30bp]{tsinghua_emblem_hd.png}}}}
\fi
\end{abstract}

\section{Introduction}




Learning generalizable bimanual manipulation policies requires
training data that cover diverse scene layouts and coordinated
interactions. However, collecting demonstrations on physical
robots is costly, limiting both data scale and coverage.
Simulation therefore offers a scalable source of manipulation
experience. RoboSynChallenge~\citep{robosynchallenge} investigates
whether large-scale synthetic demonstrations can improve policy
generalization when real-robot demonstrations are scarce.
Addressing this question requires considering not only data
volume, but also compatibility with real execution, coverage
of scene configurations, and policy adaptation to the real-data
distribution.

We present \textbf{\textit{SLA-TriMix}}, a bimanual manipulation pipeline
that combines synthetic data generation with staged policy
training. For data construction, we use 565 curated real-robot
demonstrations to guide the alignment of simulation control
and camera configurations, as well as the refinement of expert
arm assignments, grasp strategies, and execution timing.
We then expand object placement ranges under reachability,
collision, and visibility constraints. Each object's collection
range is partitioned into nine regions, with subsequent
collection prioritizing regions that contain fewer validated
trajectories. Combined with domain randomization, this pipeline
produces 9{,}000 synthetic trajectories across ten tasks,
with 900 trajectories per task.

For policy learning, we adopt SLA~\citep{sla} and introduce
\textit{TriMix}, a three-stage training schedule. Synthetic
multi-task training first uses large-scale simulated experience
to learn manipulation priors across diverse layouts.
Real-data multi-task adaptation then reduces the distribution
gap between simulation and real demonstrations, followed by
task-specific real-data fine-tuning to refine individual
manipulation skills. Through progressive adaptation, this
schedule combines the broad scene coverage of synthetic data
with the execution experience provided by real demonstrations.

In the official RoboSynChallenge real-world finals,
\textit{SLA-TriMix} placed third worldwide. The MIAA-HCC team
completed 106 of 200 trials across ten tasks, for an overall success
rate of 53\%.

\begin{samepage}
Our contributions are summarized as follows:
\begin{itemize}
  \item We present \textit{SLA-TriMix}, an integrated pipeline
  combining real-demonstration-guided data generation with
  three-stage policy training for bimanual manipulation
  with limited real demonstrations.

  \item We construct a dataset of 9{,}000 synthetic trajectories
  through simulation and expert behavior alignment,
  validation-aware spatial balancing, and domain randomization.

  \item We evaluate the complete pipeline across ten bimanual
  manipulation tasks in the official real-world finals, achieving
  53\% overall success and placing third worldwide.
\end{itemize}
\end{samepage}
\section{Training Data and Policy}
\subsection{Data Construction}

We combine official real-robot demonstrations with synthetic trajectories to construct a training dataset covering all ten RoboSynChallenge bimanual manipulation tasks. Of the 600 official real-robot demonstrations, 565 trajectories comprising 226,251 frames are retained after removing low-quality episodes and trimming irrelevant homing segments.

Synthetic data are generated using the EmbodiChain framework with the DexSim backend. We adopt two trajectory generation strategies according to the alignment requirements of each task. For tasks requiring only adjustments to key poses and execution timing, we generate joint trajectories using inverse kinematics (IK) and apply TOPP-RA for time parameterization. For tasks involving substantial differences in motion patterns or bimanual coordination, we retarget continuous end-effector trajectories from real demonstrations to new object layouts, using smooth pose mapping and demonstration-informed joint configuration priors to generate joint commands.
\subsubsection{Sim-to-Real Alignment}



Sim2Real gaps in control timing, visual observations, and manipulation strategies can limit the usefulness of synthetic demonstrations for real-world policy learning. To make synthetic data more consistent with real-robot execution, we use the official real demonstrations to guide simulator configuration and data collection refinement before data generation.
\paragraph{Control and state alignment.}
All ten tasks use a 10~Hz control rate and a 100~Hz physics update rate, with joint-target interpolation and velocity feedforward applied at each physics substep. We align the robot URDF, drive parameters, and joint limits in simulation with the physical robot.

To account for asymmetric finger configurations during grasping, we compute the gripper aperture from both finger displacements. Let \(q_1\) and \(q_2\) denote the actual displacements from the fully closed configuration, measured along each finger's opening direction, with \(q_i \in [0,0.05]\,\mathrm{m}\). The total aperture \(g\) and normalized opening \(s\) are defined as
\[
g=q_1+q_2,\qquad
s=\frac{g}{0.1\,\mathrm{m}}
=\frac{1}{2}\left(
\frac{q_1}{0.05\,\mathrm{m}}
+\frac{q_2}{0.05\,\mathrm{m}}
\right).
\]
In implementation, we normalize each finger's opening displacement using its own joint limits and average the resulting values. Since both fingers have the same travel in the current model, this is equivalent to the expression above. Here, \(s=0\) denotes full closure, and \(s=1\) denotes full opening with a total aperture of 100~mm.

\paragraph{Visual alignment.}
Visual alignment comprises camera calibration and scene appearance reconstruction. Using the Click-bell task as an example, we compare real and rendered images at matched joint configurations and fit the wrist-camera extrinsics using gripper silhouettes, fingertip locations, and bell-button positions as references. The fitted poses serve as the baseline for subsequent camera randomization. For appearance reconstruction, we use GPT-6 Astra in Codex to operate Blender through Blender MCP, reconstructing scene assets from real-object photographs and demonstration frames.

\subsubsection{Coverage-Aware Initial-State Sampling}
\begin{figure}[t]
  \centering
  \iflatexml
    \includegraphics[alt={Ten scatter plots compare object positions in real demonstrations (open circles) and collected simulations (small dots). Colors distinguish objects within each task. Simulated positions cover more of the outlined regions.},width=\linewidth]{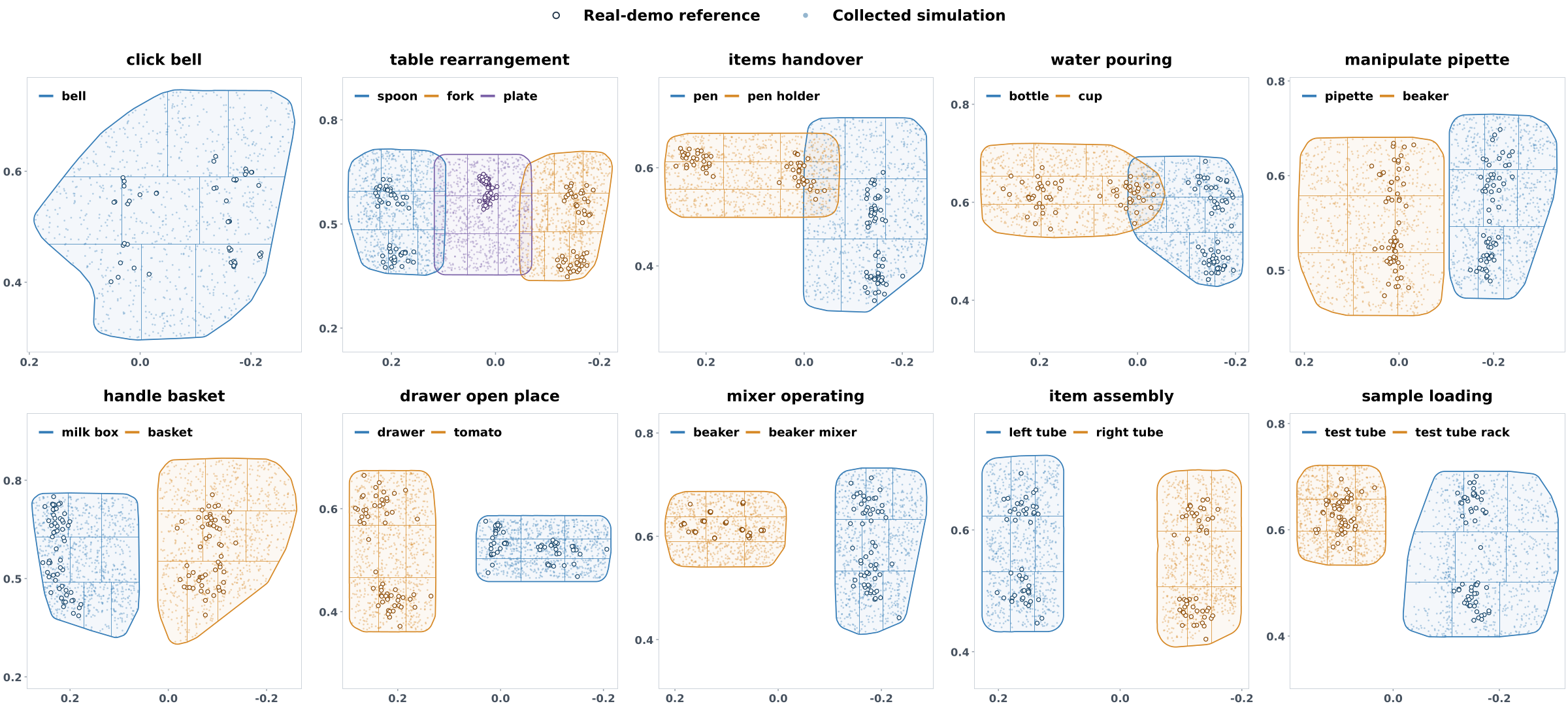}
  \else
    \includegraphics[width=\linewidth]{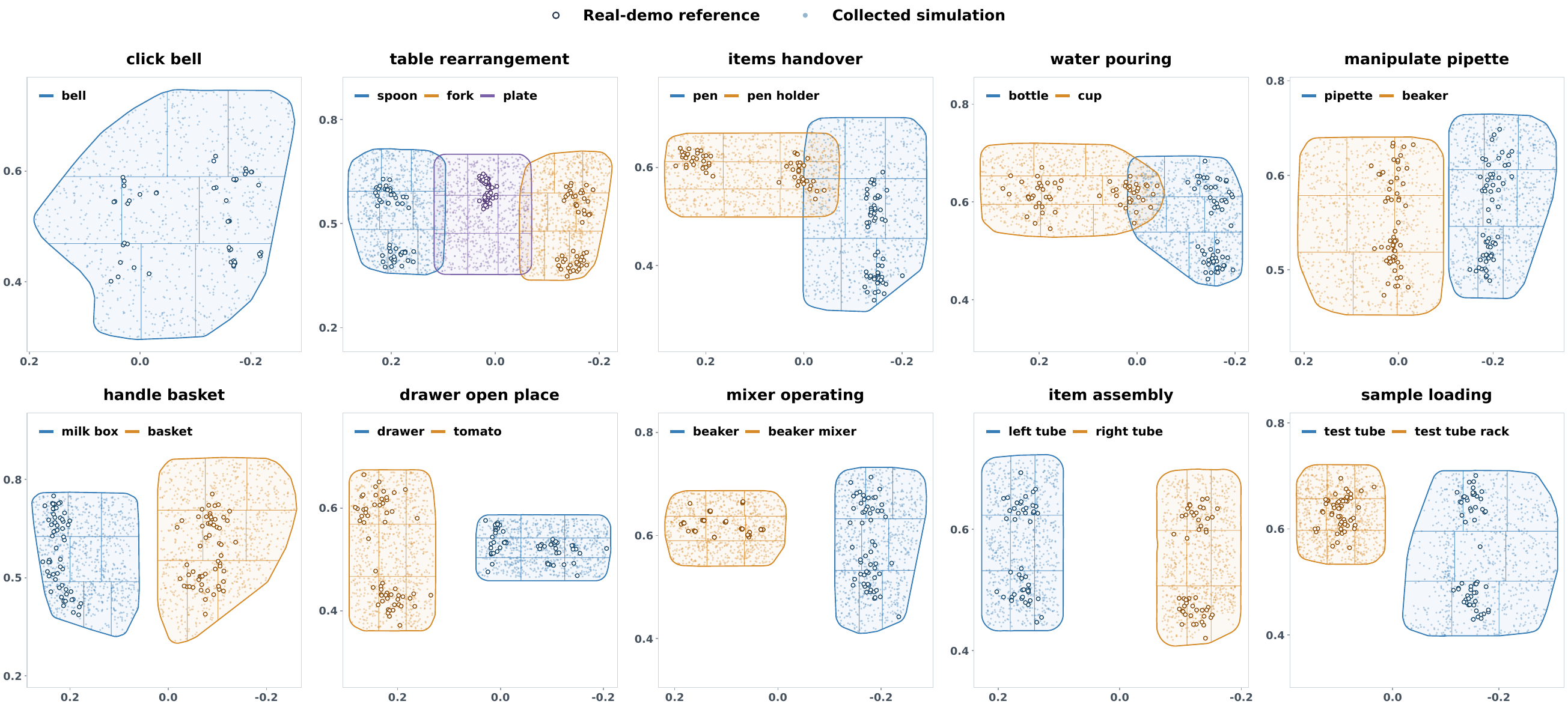}
  \fi
  \caption{Data collection showcase.}
  \label{fig:distribution}
\end{figure}


The official simulation data have limited spatial coverage, which may restrict policy generalization across scene layouts. Since expert success rates vary across initial configurations, relying solely on the official trajectories may also bias the training data toward regions with higher success rates. We therefore define feasible sampling ranges for initial object layouts using real-robot demonstrations and simulation configurations, and adjust subsequent collection based on existing trajectory counts in each region to cover demonstrated placements and improve spatial balance.

\paragraph{Range construction.}
To cover the object placements represented in the real demonstrations, we extract the absolute joint positions at grasping events and apply forward kinematics (FK) to compute end-effector poses in the corresponding arm-base frames. We then transform these poses into a common world frame using the respective mounting transforms of the left and right arm bases. The resulting grasp positions serve as approximate references for object locations. We construct candidate sampling ranges that encompass these estimates and expand them outward to broaden the spatial coverage of initial object layouts.

\paragraph{Balanced data collection.}
To promote balanced spatial coverage in the training data, we partition each object's collection range into nine equal-area regions and assign the same target number of accepted trajectories to each region. Positions are sampled randomly within each region, subject to the feasibility constraints above. During collection, we prioritize regions with fewer accepted trajectories and update the corresponding counts only after a trajectory passes validation and is saved. By allocating collection according to retained trajectory counts, we aim to mitigate the sampling bias caused by differences in generation success across regions.
\subsubsection{Domain randomization.}
\begin{table*}[t]
\centering
\caption{Task-specific object settings. Scale factors are relative
to aligned reference assets. Intervals denote uniform sampling;
single values denote fixed settings. Masses are reported in grams.}
\label{tab:object_randomization}
\label{tab:domain_randomization}
\footnotesize
\setlength{\tabcolsep}{4pt}
\renewcommand{\arraystretch}{1.08}
\begin{tabularx}{\textwidth}{
    @{}p{0.19\textwidth}YY@{}
}
\toprule
Task & Scale factor & Mass (g) \\
\midrule
click bell
& bell: $[0.80, 1.20]$
& bell: $54$ \\

table rearrangement
& All: $[0.90, 1.10]$
& plate: $1{,}000$; fork/spoon: $10$ each \\

items handover
& pen: $[0.95, 1.05]$; pen holder: $1.00$
& pen: $[10, 20]$; pen holder: $[60, 120]$ \\

water pouring
& All: $1.00$; five bottle variants
& bottle: $[30, 200]$; cup: $[10, 30]$ \\

manipulate pipette
& All: $1.00$
& pipette: $[63, 123]$; beaker: $50$ \\

handle basket
& All: $[0.95, 1.05]$
& milk box/basket: $25$ each \\

drawer open place
& drawer: $[0.97, 1.03]$; tomato: $[0.95, 1.05]$
& drawer: $700$; tomato: $100$ \\

mixer operating
& beaker XY: $[0.95, 1.05]$, Z: $1.00$;
  \newline beaker~mixer: $[0.97, 1.03]$
& beaker: $100$; beaker mixer: $5{,}002.4$ \\

item assembly
& All: $1.00$
& left tube/right tube: $[20, 60]$ each \\

sample loading
& All: $1.00$
& test tube: $[20, 40]$; test tube rack: $250$ \\
\bottomrule
\end{tabularx}
\end{table*}

\begin{figure}[!htbp]
  \centering
  \iflatexml
    \includegraphics[alt={Overhead views of the RoboTwin and EmbodiedSmith distractor collections. Gray trays hold objects of different shapes, sizes, and colors, including tools, containers, and small household items.},width=\linewidth]{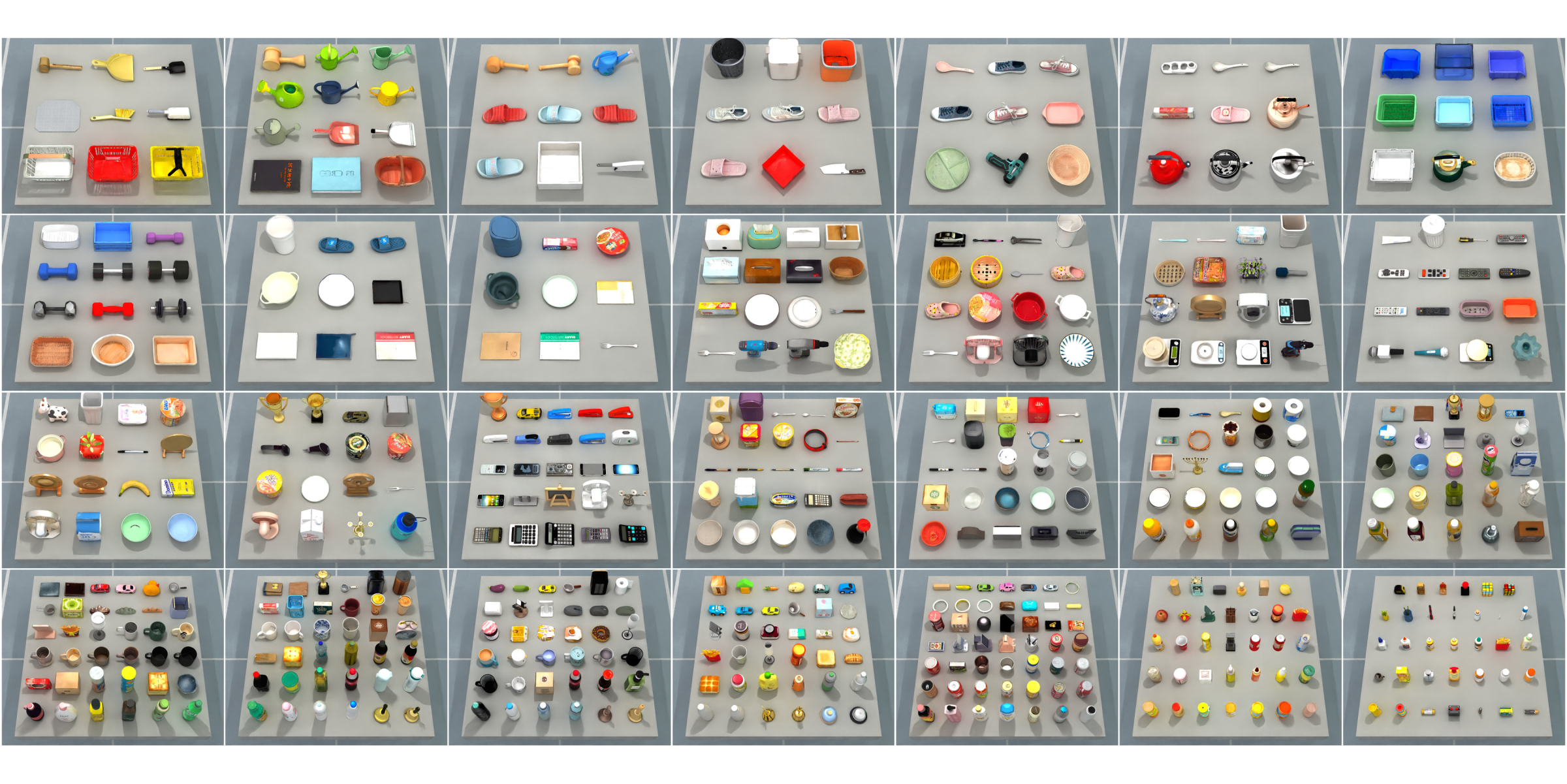}
  \else
    \includegraphics[width=\linewidth]{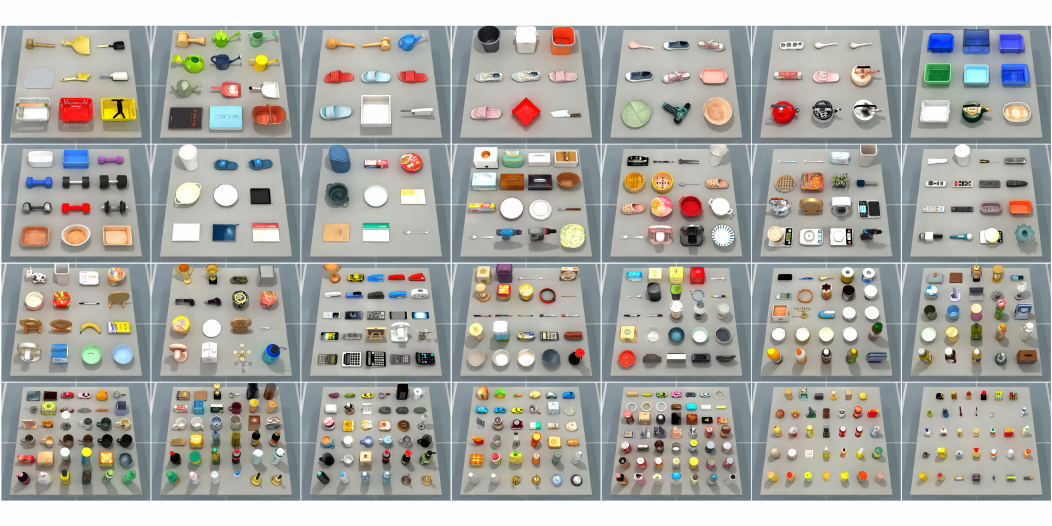}
  \fi
  \caption{Distractor assets from RoboTwin and EmbodiedSmith.}
  \label{fig:object_randomization}
\end{figure}

\begin{table*}[t]
\centering
\caption{Shared distractor and camera randomization settings.
Parameters are sampled at episode reset. Distractor placement
satisfies visibility and collision-clearance constraints.}
\label{tab:shared_randomization}
\footnotesize
\setlength{\tabcolsep}{4pt}
\renewcommand{\arraystretch}{1.08}
\begin{tabularx}{\textwidth}{
    @{}p{0.19\textwidth}p{0.17\textwidth}Y@{}
}
\toprule
Component & Parameter & Setting \\
\midrule
Distractors
& Count
& $0$ / $1$--$3$ / $4$--$7$ / $8$--$10$
  with probabilities $15\%$ / $35\%$ / $30\%$ / $20\%$;
  \newline uniform integer sampling within each bin \\

Distractors
& Placement; yaw
& Valid tabletop positions;
  yaw $\in [-180^\circ, 180^\circ]$ \\

Overhead camera
& Intrinsics
& $\Delta f_x, \Delta f_y \in [-20, 20]$ px \\

Overhead camera
& Extrinsics
& Position: $\Delta x, \Delta y \in [-2, 2]$ cm,
  $\Delta z \in [-5, 5]$ cm;
  look-at target: $\Delta x, \Delta y \in [-2, 2]$ cm,
  $\Delta z = 0$ \\

Wrist cameras
& Intrinsics; extrinsics
& $\Delta f_x, \Delta f_y \in [-10, 30]$ px;
  local translation: $\Delta x, \Delta y \in [-0.5, 0.5]$ cm,
  $\Delta z \in [0, 0.5]$ cm;
  local rotation: each Euler angle $\in [-0.026, 0.026]$ rad \\
\bottomrule
\end{tabularx}
\end{table*}
To reduce overfitting, we randomize distractors, object properties, and camera parameters around the aligned simulation settings (\hyperref[tab:object_randomization]{Table~\ref*{tab:object_randomization}} and \hyperref[tab:shared_randomization]{Table~\ref*{tab:shared_randomization}}). At episode reset, we sample distractors from 578 assets in 92 categories drawn from RoboTwin~\citep{chen2025robotwin} and EmbodiedSmith~\citep{embodiedsmith} (\hyperref[fig:object_randomization]{Figure~\ref*{fig:object_randomization}}). We exclude objects similar to task targets and favor less frequently used assets. We check placements for stability, collisions, keypoint visibility, and interference with manipulation paths, then resample or remove invalid placements. We vary object scale by task and mass for selected objects. We perturb the intrinsics and extrinsics of all three cameras, sampling the two wrists independently and holding the perturbations fixed throughout each episode.
\FloatBarrier

\begin{samepage}
\subsection{Policy and Training}

We initialize from SLA~\citep{sla}, a $\pi_{0.5}$-based vision-language-action (VLA) policy~\citep{pi05}. The model takes three RGB views (overhead, left wrist, and right wrist), a language instruction, and a 14-dimensional proprioceptive state comprising six joints and one gripper per arm. It predicts a 50-step sequence of dual-arm joint and gripper actions through flow matching.  
\par
\end{samepage}
\subsubsection{Spatial Feature Distillation}
Following SLA, we introduce explicit geometric supervision into VLA visual representations using a frozen OmniVGGT~\citep{omnivggt} teacher. Given multi-view images, OmniVGGT extracts spatial features that serve as view- and location-specific supervision targets. We project intermediate visual embeddings from the VLA backbone into the teacher feature space and align corresponding features from the same view and spatial location using a mean cosine distance loss:
\[
\mathcal{L}_{\mathrm{align}} = \frac{1}{N}\sum_{i=1}^{N}\left[1-\mathcal{S}(\mathbf{z}_i,\mathbf{y}_i)\right],
\]
where $\mathcal{S}$ denotes cosine similarity, $\mathbf{z}_i$ is a projected VLA visual embedding, and $\mathbf{y}_i$ is its corresponding OmniVGGT feature.
Here, $N$ denotes the number of valid image tokens in each example;
tokens in padded image regions are excluded, and the loss is
averaged over the batch.
We use a two-layer MLP projector to align image-token embeddings
from the 13th block of the VLA backbone with
final-layer OmniVGGT features.
The resulting alignment loss is incorporated into the action learning objective:
\[
\mathcal{L}_{\mathrm{base}} = \mathcal{L}_{\mathrm{action}} + \alpha\,\mathcal{L}_{\mathrm{align}},
\]
with $\alpha=0.5$ as in SLA's released real-robot recipe.
This objective encourages the VLA to retain spatially informative representations relevant to gripper--object geometry, approach directions, and placement relationships. We retain $\mathcal{L}_{\mathrm{align}}$ throughout subsequent training stages to preserve and adapt spatial representations as the policy learns from the downstream task distribution.

\subsubsection{State Dropout}
In addition to spatial feature supervision, we drop the entire state-token
segment with probability $p=0.25$ during training to mitigate proprioceptive
shortcuts and encourage reliance on visual observations~\citep{shortcut}.
Full state inputs are retained at inference.

\subsubsection{Three-Stage Training}
As shown in \hyperref[tab:training-schedule]{Table~\ref*{tab:training-schedule}}, we follow a three-stage
schedule: simulation multi-task training, real-robot multi-task adaptation,
and task-specific fine-tuning. Simulation training exposes the policy to the
scene and object variation of the synthetic data, real-robot training adapts
it to real images and execution, and task-specific fine-tuning specializes it
to each task. Throughout training, we use a batch size of 64, the AdamW
optimizer, and an exponential moving average (EMA) decay of 0.999.
Joint actions are offsets from the current state, while gripper
actions are absolute openings. We apply quantile normalization
using statistics computed from the training data. In the multi-task
stages, each task is sampled with equal probability regardless of its number
of frames. In Stage 1, we use a cosine learning-rate schedule with
1{,}000 warm-up steps and a peak of $2.5\times10^{-5}$.
The peak learning rate is $2\times10^{-5}$ in Stages 2 and $5\times10^{-6}$ in Stages 3.


\subsection{Deployment}


We deploy the trained policy using receding-horizon control, executing part of each predicted action sequence while preparing the next plan in the background. Latency-aware execution and temporal smoothing address delays and discontinuities at chunk boundaries.

\textbf{Continuous execution.} The policy predicts an action horizon of $H=50$, with a nominal executed chunk length of $K$ control steps. Following latency-aware execution~\citep{black2025realtime}, buffered chunks allow inference to overlap with action execution. We use SimpleRTC~\citep{lin2026holobrain} to blend the clean-action estimate with the unused previous plan during sampling. The prefix corresponding to the expected inference delay is constrained to that plan; the history weight then decreases to zero over a subsequent transition window. 

\begin{table}[t]
  \centering
  \caption{Three-stage training schedule.}
  \label{tab:training-schedule}
  \small
  \begin{tabularx}{\linewidth}{@{}cXl@{}}
    \toprule
    Stage & Training data & Steps \\
    \midrule
    1 & Simulation data from all ten tasks & 30{,}000 \\
    2 & Real-robot demonstrations from all ten tasks & 20{,}000 \\
    3 & Real-robot data for each individual task & 10{,}000 per task \\
    \bottomrule
  \end{tabularx}
\end{table}

\section{Evaluation and Results}
\label{sec:results}
\paragraph{Evaluation Setting.}
The official RoboSynChallenge real-world finals comprised 200 trials,
with 20 trials for each of the ten bimanual manipulation tasks. We
report per-task and overall success rates as the proportions of
trials completed successfully.

\paragraph{Evaluation Results.}
SLA-TriMix completed 106 of 200 trials for MIAA-HCC, achieving
53\% overall success and placing third worldwide.
As shown in \hyperref[tab:results]{Table~\ref*{tab:results}}, Items Handover reached
100\%, Handle Basket reached 90\%, and both Click Bell and Table
Rearrangement reached 85\%. Item Assembly recorded no successes.
\begin{table}[htbp]
  \centering
  \caption{Per-task success rates in the RoboSynChallenge real-world finals.}
  \label{tab:results}
  \small
  \begin{tabular}{@{}lrr@{}}
    \toprule
    Task & Successes / Trials & Success Rate \\
    \midrule
    Click Bell            & 17/20 & 85\%  \\
    Drawer Open \& Place  & 12/20 & 60\%  \\
    Handle Basket        & 18/20 & 90\%  \\
    Item Assembly        &  0/20 & 0\%   \\
    Items Handover       & 20/20 & 100\% \\
    Manipulate Pipette   &  3/20 & 15\%  \\
    Mixer Operating      &  9/20 & 45\%  \\
    Sample Loading       &  7/20 & 35\%  \\
    Table Rearrangement  & 17/20 & 85\%  \\
    Water Pouring        &  3/20 & 15\%  \\
    \midrule
    \textbf{Overall} & \textbf{106/200} & \textbf{53\%} \\
    \bottomrule
  \end{tabular}
\end{table}

\begin{figure}[p]
  \centering
  \iflatexml
    \includegraphics[alt={Nine rows show real robot trials, with six successive frames per row read from left to right. Tasks include pressing a bell, opening a drawer and placing an object, handling a basket, handing over an item, using a pipette, operating a mixer, loading a sample, rearranging tableware, and pouring water.},width=\linewidth,height=0.92\textheight,keepaspectratio]{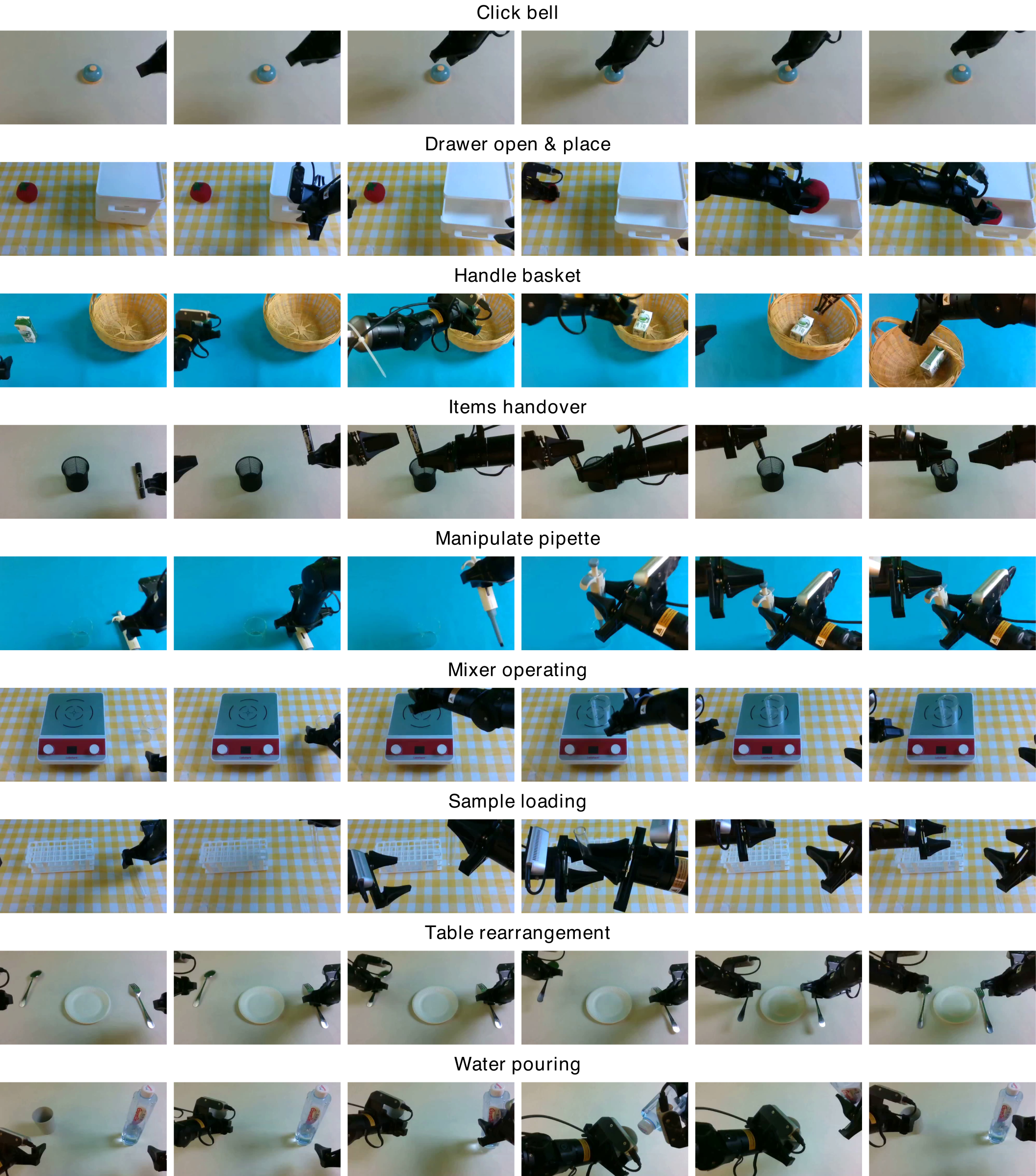}
  \else
    \includegraphics[width=\linewidth,height=0.92\textheight,keepaspectratio]{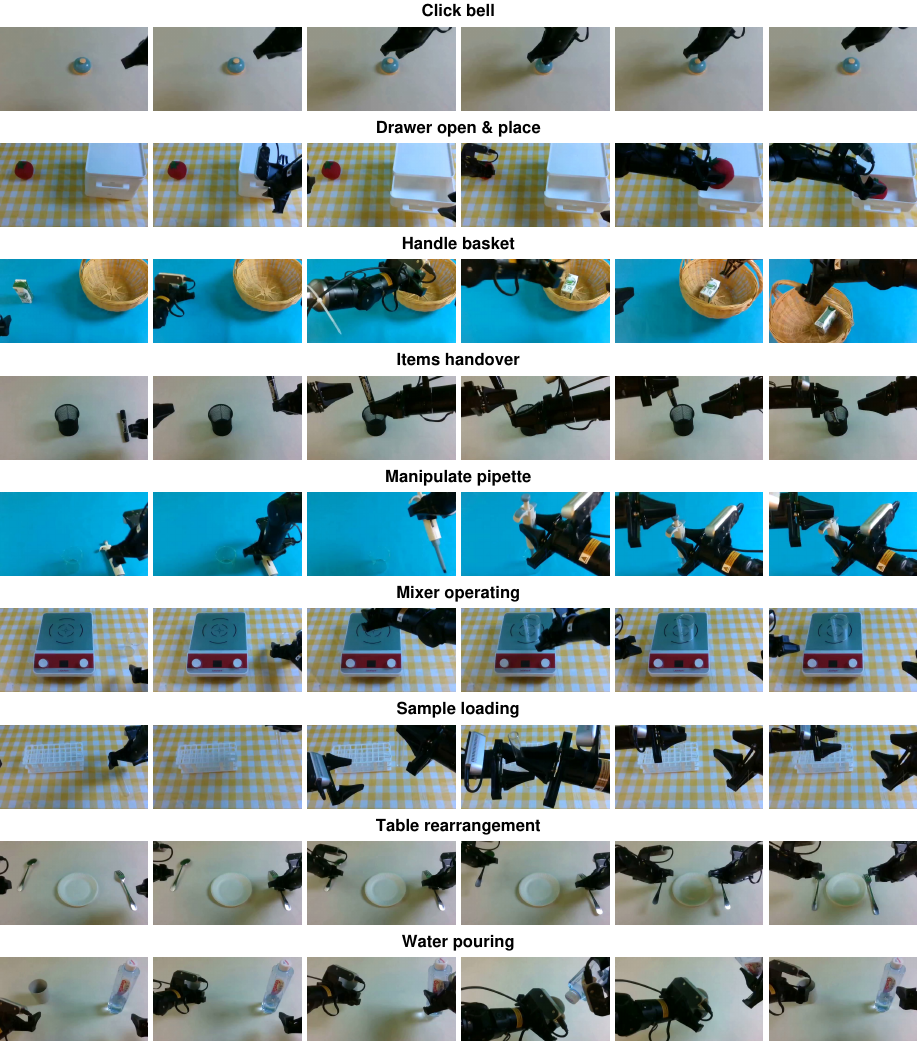}
  \fi
  \caption{Real-robot manipulation sequences.}
  \label{fig:real_robot_keyframes}
\end{figure}

\hyperref[fig:real_robot_keyframes]{Figure~\ref*{fig:real_robot_keyframes}} shows examples from bench recordings.

\paragraph{Failure Analysis.}
We analyze observed failures across the ten tasks. These qualitative observations identify limitations for further study.

1.\textbf{Target selection.} \textit{Click Bell} failures include targets near the overhead image boundary and missed 
    approaches; \textit{Sample Loading} sometimes involves distractors rather than the tube.
    
2.\textbf{Object retention and recovery.} Some \textit{Item Assembly} rollouts continue manipulating after losing a part, while \textit{Sample Loading} can proceed toward the rack after losing the tube. 

3.\textbf{Terminal completion and diagnosis.} Contact does not establish sufficient button travel, valid assembly, or stable placement.

These failure cases highlight the need to detect deviations between actual execution and the intended task and adjust subsequent actions accordingly. Future work will therefore explore execution monitoring and recovery mechanisms, drawing on parallel VLM-based monitoring approaches such as Spotter~\citep{li2026spotter}.



\begin{samepage}
\section{Conclusion}

We present a synthetic data generation and policy training pipeline for ten bimanual manipulation tasks in RoboSynChallenge. By aligning simulation control, visual observations, and expert behaviors with real-robot demonstrations, we construct 9,000 synthetic trajectories comprising approximately 3.75 million frames, alongside 565 curated real-robot demonstrations. In the official real-world finals, SLA-TriMix completed 106 of 200 trials (53\% success) and placed third worldwide. We further identify spatial coverage, target observability, grasp retention, and execution configuration as important factors influencing task performance. These observations motivate controlled evaluation of how these factors affect task success.

\end{samepage}


\end{document}